\documentclass{ecai}
\usepackage{graphicx,multirow,url,amsmath}
\usepackage{latexsym,xcolor}

\begin{document}

\begin{frontmatter}

\title{XFLT: Exploring Techniques for Generating Cross Lingual Factually Grounded Long Text}




\author{Bhavyajeet Singh\textsuperscript{*a}, Aditya Hari\textsuperscript{*a}, Rahul Mehta\textsuperscript{a}, Tushar Abhishek\textsuperscript{a,b}, Manish Gupta\textsuperscript{a,b}, Vasudeva Varma\textsuperscript{a}}
\address{\textsuperscript{a}IIIT Hyderabad, India, \textsuperscript{b}Microsoft}


\begin{abstract}

Multiple business scenarios require an automated generation of descriptive human-readable long text from structured input data, where the source is typically a high-resource language and the target is a low or medium resource language. 
We define the Cross-Lingual Fact to Long Text Generation (XFLT) as a novel natural language generation (NLG) task that involves generating descriptive and human-readable long text in a target language from structured input data (such as fact triples) in a source language. 
XFLT is challenging because of (a) hallucinatory nature of the state-of-the-art NLG models, (b) lack of good quality training data, and (c) lack of a suitable cross-lingual NLG metric.
Unfortunately previous work focuses on different related problem settings (cross-lingual facts to \emph{short text} or \emph{monolingual} graph to text) and has made no efforts to handle hallucinations.
In this paper, we contribute a novel dataset, \textsc{XLAlign} with over 64,000 paragraphs across 12 different languages, and English facts. We propose a novel solution to the XFLT task which addresses these challenges by training multilingual Transformer-based encoder-decoder models with coverage prompts and grounded decoding. Further, it improves on the XFLT quality by defining task-specific reward functions and training on them using reinforcement learning. 
On \textsc{XLAlign}, we compare this novel solution with several strong baselines using a new metric, cross-lingual PARENT. 
We also make our code and data publicly available\footref{datafootnote}.

\end{abstract}
\end{frontmatter}

\section{Introduction}

Fact-to-text (F2T) generation~\cite{reiter1997building} is the task of transforming structured data (like fact triples) into natural language. F2T systems have been shown to be critical in many downstream applications like automated dialog systems~\cite{wen2016multi}, domain-specific chatbots~\cite{novikova2017e2e}, open domain question answering~\cite{chen2020kgpt}, authoring sports reports~\cite{chen2008learning}, financial reports~\cite{plachouras2016interacting}, news reports~\cite{leppanen2017data}, generating informative texts such as Wikipedia articles, etc. Unfortunately most of such systems are mono-lingual (typically English only) and also generate short text. Mono-lingual fact-to-text generation tends to suffer from the problem of data sparsity for low-resource languages.

\emph{Cross-lingual} fact to \emph{long} text (XFLT) systems could be useful across several business domains like healthcare, sports, travel, education, and reporting. In healthcare, English medical records can be used to generate patient summaries in regional languages. Drug information leaflets can be curated in different languages from English ingredients and effects. Summary of health insurance policies can be generated in different languages from English terms and conditions. English facts and warnings can be used to create public health alerts and advisories in different languages. Similarly, in sports, English statistics about events and players can be used to compose match reports, sports news, athlete biographies, and sports history essays in different languages. In tourism and travel, XFLT tools could help generate travel guides, hotel reviews, travel itinerary summary, travel blogs, travel advisories, travel-related news across languages given English facts.

\begin{figure*}
    \centering
    \includegraphics[width=0.9\textwidth]{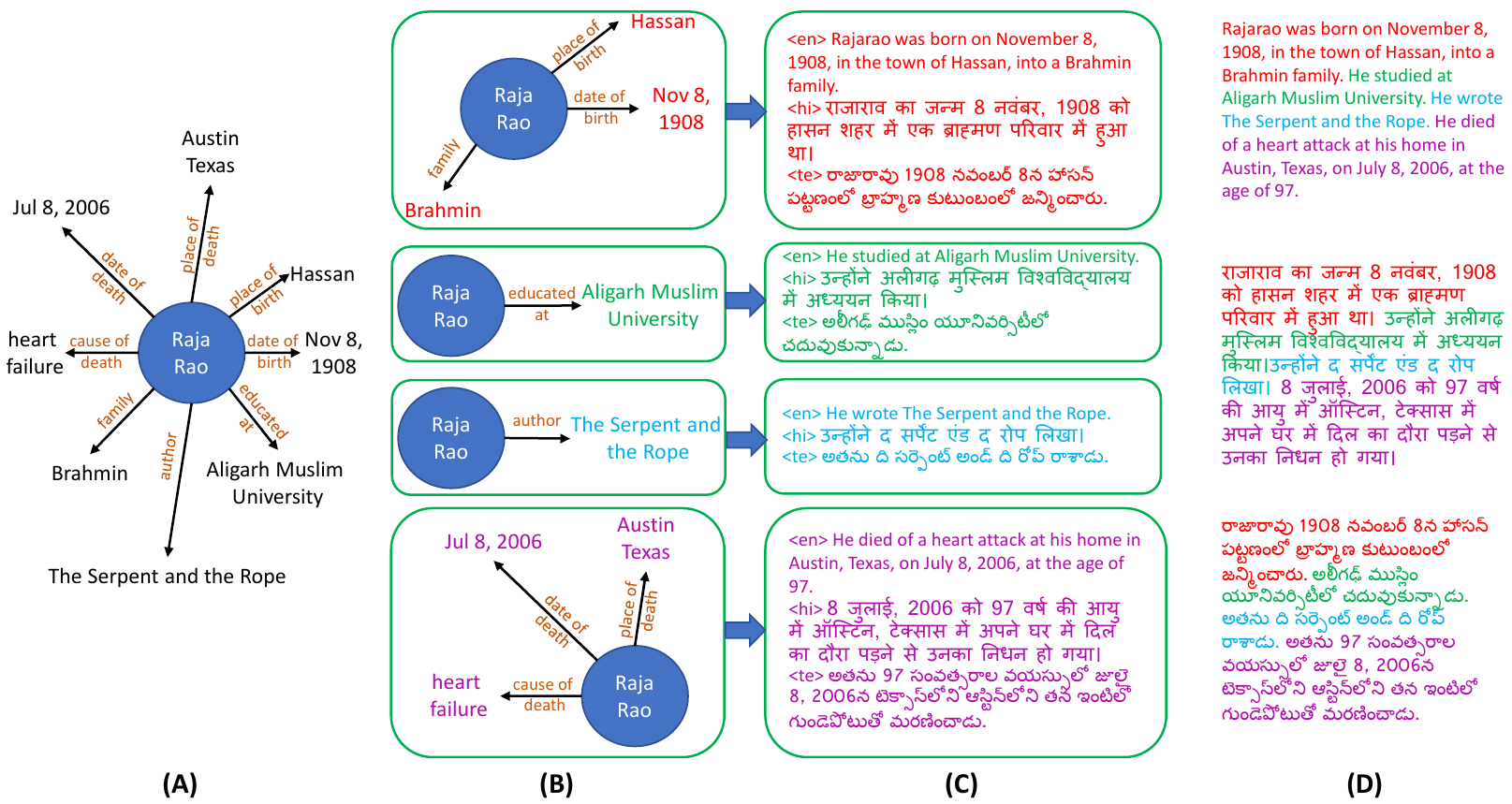}
    \caption{XFLT example: Generating English, Hindi and Telugu paragraphs to capture semantics from English facts}
    \label{fig:example}
\end{figure*}

Hence, in this paper, we study the XFLT task where the input is a bunch of English fact triples (subject, verb, object) related to an entity. The output is a paragraph in another target language which is expected to capture all the semantic information in English facts without hallucination. The solution is also expected to group related semantic information from facts into coherent sentences which appear in an appropriate order with smooth transitions. Fig.~\ref{fig:example} shows an example.

The XFLT problem involves multiple challenges: (a) hallucination, (b) partially aligned training data, and (c) lack of an appropriate evaluation metric. NLG models have been notorious for generating hallucinatory text especially in long text generation settings. Further, although some labeled data exists for cross-lingual fact to \emph{short} text (XF2T)~\cite{abhishek2022xalign}, ground truth sentence is only partially aligned with input English facts. 
Only 10\% of the sentences in the dataset have complete coverage with respect to their corresponding facts.  
Leveraging, such a dataset for cross-lingual fact to \emph{long} text (XFLT) brings its own challenges. Lastly, while there exist source-dependent metrics like BLEURT~\cite{sellam2020bleurt} and PARENT~\cite{dhingra2019handling}, they are defined only for monolingual scenarios where input and output are in the same language. How do we define a similar source-dependent metric for our cross-lingual setting? 

Like English fact-to-text (F2T) systems~\cite{lebret2016wikibio,mei2016talk,vougiouklis2018neural,shahidi2020two,nema2018generating,ribeiro2021investigating,zhao2020bridging,chen2020kgpt,fu2020partially}, recently there have been some efforts on multilingual and cross-lingual neural RDF verbalizers~\cite{abhishek2022xalign,moussallem2020nabu,gardent2017creating}. But they focus on generating short outputs, typically one sentence only. To the best of our knowledge, this is the first work that attempts to perform cross-lingual fact to \emph{long} text generation. The ground truth generations in our dataset are 2.89 sentences long on average, where more than 40K examples have more than 3 sentences. 

Given a dataset with partially aligned cross-lingual facts and sentences, our approach consists of two main modules: fact organizer and long text generator. Fact organizer clusters facts into logical groups and also predicts a sequence order over these groups. The long text generator is a multilingual Transformer-based encoder-decoder model with the following training recipe. The coverage prompts and grounded decoding tricks help us address the hallucination problem to a significant extent. Further, we obtain better quality output with deep reinforcement learning (RL) using task-specific reward functions which motivate the model to generate outputs which are (a) syntactically aligned to ground truth output and (b) semantically aligned to input English facts.

Overall, in this paper we make the following contributions.
\begin{itemize}
    \item We propose a novel problem: Cross-lingual fact to long text generation (XFLT), and a novel dataset, \textsc{XLAlign}.
    \item We propose a modular approach which uses coverage prompts and grounded decoding to reduce hallucination and deep reinforcement learning to improve quality.
    \item Our best model achieves a BLEU of 23 and cross-lingual PARENT score of 56. We make our code and data publicly available\footnote{\url{https://drive.google.com/file/d/1sHgcwXKribjrm2grbs-LzXUUqXQitD2N/}\label{datafootnote}}.
\end{itemize}

The remainder of the paper is organized as follows. We discuss related work in Section~\ref{sec:relatedWork}. We discuss details of the two modules of our proposed system in Section~\ref{sec:approach}. We discuss dataset details, experiments and results in Section~\ref{sec:experiments}. Finally we conclude with a brief summary in Section~\ref{sec:conclusion}.


\section{Related Work}
\label{sec:relatedWork}
\subsection{Fact to Text Generation}

Initial F2T methods were template-based and were therefore proposed on domain-specific data like medical~\cite{bontcheva2004automatic}, cooking~\cite{cimiano2013exploiting}, person~\cite{duma2013generating}, etc. They align entities in RDF triples with entities mentioned in sentences, extract templates from the aligned sentences, and use templates to generate sentences given facts for new entities. Template-based methods are brittle and do not generalize well.

Recently, Seq-2-seq neural methods~\cite{lebret2016wikibio,mei2016talk} have become popular for F2T. These include vanilla LSTMs~\cite{vougiouklis2018neural}, LSTM encoder-decoder model with copy mechanism~\cite{shahidi2020two}, LSTMs with hierarchical attentive encoder~\cite{nema2018generating}, pretrained Transformer based models~\cite{ribeiro2021investigating} like BART~\cite{lewis2020bart} and T5~\cite{raffel2020exploring}.
Richer encoding of the input triples has also been investigated using a combination of graph convolutional networks and Transformers~\cite{zhao2020bridging}, triple hierarchical attention networks~\cite{chen2020kgpt}, or Transformers with special fact-aware input embeddings~\cite{chen2020kgpt}. Some recent work also explores specific F2T settings like plan generation when the order of occurrence of facts in text is available~\cite{zhao2020bridging} or partially aligned F2T when the text covers more facts than those mentioned in the input~\cite{fu2020partially}. Like our work, some studies~\cite{chen2021wikitablet,puduppully2019data,wiseman2017challenges} perform fact to long text generation. However, all of these methods focus on English F2T only.  

\subsection{Cross-Lingual Fact to Short Text Generation (XFST)}
Our work is most related to fact verbalization tasks~\cite{abhishek2022xalign,moussallem2020nabu,gardent2017creating} where the focus is to use facts to generate short text. Abhishek et al.~\cite{abhishek2022xalign} perform cross-lingual fact to short text generation for 8 languages where each instance has 2.02 facts per instance and 19.8 words in the output text on average. Sagare et al.~\cite{sagare2022xf2t} extended this work to 12 languages. Gardent et al.~\cite{gardent2017creating} proposed the WebNLG dataset which contains data for English and Russian where each instance has 2.6 facts per instance and 23.7 words in the output text on average. Ferreira et al.~\cite{ferreira2018enriching} further enriched the corpus to include German as well. Moussallem et al.~\cite{moussallem2020nabu} verbalize RDF
data to German, Russian, and English using the enriched WebNLG data, and experiment with an encoder-decoder
architecture. As against these, we propose XFLT where the focus is on \emph{long} text generation in a cross-lingual manner.
Further, from a knowledge graph (KG) and text linking perspective, our work is related to tasks like entity linking (link mention in a sentence to a KG entity)~\cite{botha2020entity} and fact linking (linking sentence to a set of facts)~\cite{kolluru2021multilingual}. As against this, XFLT is the problem of generating a paragraph given a set of facts.

Recently there has been a lot of work on cross-lingual NLG tasks like machine translation~\cite{chi2021mt6,liu2020multilingual}, question generation~\cite{chi2020cross,mitra2021zero}, news title generation~\cite{liang2020xglue}, and  summarization~\cite{zhu2019ncls,taunk2023xwikigen} thanks to models like XNLG~\cite{chi2020cross}, mBART~\cite{liu2020multilingual}, mT5~\cite{xue2021mt5}, etc. In this work, we investigate effectiveness of multiple modeling techniques for the XFLT task. 

\subsection{Source-Dependent Text Generation Metrics}
Sai et al.~\cite{sai2022survey} provide a survey of evaluation metrics used for NLG systems. Evaluation metrics for text generation like BLEU and ROUGE rely on the reference text. This is problematic when the reference and the source do not align entirely. Datasets for fact to text tasks are partially aligned, i.e., the reference text may have extra information not specifically mentioned in the input text. Hence, a source-dependent metric is suitable for fact to text tasks. Dhingra et al.~\cite{dhingra2019handling} proposed PARENT as an NLG source-dependent metric that aligns n-grams from the reference and generated texts to the input text before computing their precision and recall. They show that PARENT correlates with human judgments better than other text generation metrics like BLEU, ROUGE, METEOR, CIDEr and CIDErD. However, PARENT works for monolingual tasks only since it relies on string matching. XFLT involves cross-lingual modeling and hence needs an adaptation of the PARENT metric for cross-lingual scenario. Hence, we propose XPARENT, which is a modified version of PARENT adapted for cross-lingual settings.


\section{The Proposed Cross Lingual Fact to Long Text Generation System}
\label{sec:approach}
Our dataset $D$ containing $N$ instances can be represented as $D=\{F_i, T_i, l_i\}_{i=1}^N$ where each instance $D_i$ contains a set of $|F_i|$ English facts $F_i=\{f_j\}_{j=1}^{|F_i|}$ and an ordered list of aligned $|T_i|$ target sentences $T_i=[t_k]_{k=1}^{|T_i|}$ in the desired language $l_i$. A fact $f_j$ is a tuple composed of subject $s_j$, relation $r_j$, object $o_j$ and $m$ qualifiers $Q={q_1, q_2,\ldots, q_m}$. Each qualifier provides more information about the fact. Each of the qualifiers $\{q_j\}_{j=1}^m$ can be linked to the fact using a fact-level property which we call as qualifier relation $qr_j$. For example, consider the sentence: ``Narendra Modi was the Chief Minister of Gujarat from 7 October 2001 to 22 May 2014, preceded by Keshubhai Patel and succeeded by Anandiben Patel.'' This can be represented by a fact where subject is ``Narendra Modi'', relation is ``position held'', object is ``Chief Minister of Gujarat'' and there are 4 qualifiers each with their qualifier relations as follows: (1) $q_1$=``7 October 2001'', $qr_1$=``start time'', (2) $q_2$=``22 May 2014'', $qr_2$=``end time'', (3) $q_3$=``Keshubhai Patel'', $qr_3$=``replaces'', and (4) $q_4$=``Anandiben Patel'', $qr_4$=``replaced by''. Further, the alignment between every target sentence $t_k$ and set of English facts $f_j$ is also provided as part of the dataset. We represent the aligned set of facts for target sentence $t_k$ by $A(t_k)$. 

\begin{figure*}[!t]
    \centering
    \includegraphics[width=0.7\textwidth]{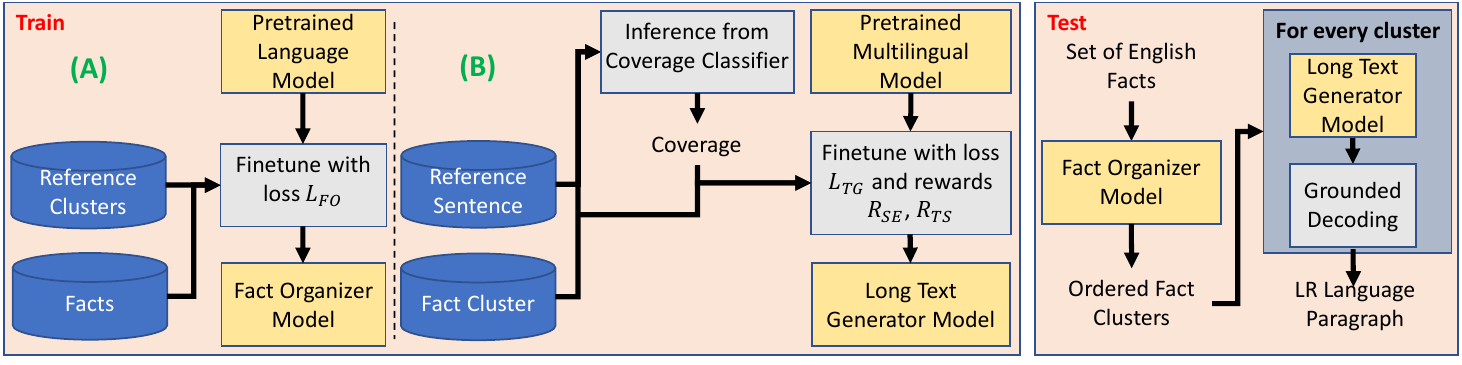}
    \caption{Proposed pipeline for cross-lingual fact to long text generation. Training involves finetuning (A) Fact Organizer Model and (B) Long Text Generation Model.}
    \label{fig:arch}
\end{figure*}

Given the dataset $D$, our approach consists of a pipeline with two modules: fact organizer and long text generator. Fig.~\ref{fig:arch} shows the broad architecture of our proposed pipeline. We discuss details of these modules in this section.

\subsection{Fact Organizer Training}
For every instance $D_i\in D$, fact organizer clusters its facts $\{f_j\}_{j=1}^{|F_i|}$ into an ordered list of logical groups $G_i=g_1,g_2,\ldots,g_{|G_i|}$. Facts that align with a target sentence $t_k$, i.e., $A(t_k)$ should belong to the same logical group. Thus, ideally, there should be a logical group corresponding to each target sentence, i.e., $|G_i|=|T_i|$. Each logical group can consist of different number of facts. Also, each fact can belong to multiple logical groups. 

We use an English Transformer-based encoder-decoder pretrained model for modeling the fact organizer. Each fact $f_j$ is encoded as a string and the overall input consists of a concatenation of such strings across all facts in $F_i$. The string representation for a fact $f_j$ is ``$\langle S\rangle  s_j \langle R\rangle  r_j \langle O\rangle  o_j \langle R\rangle  qr_{j_1} \langle O\rangle  q_{j_1}  \langle R\rangle  qr_{j_2} \langle O\rangle q_{j_2} \ldots$  $\langle R\rangle  qr_{j_m} \langle O\rangle  q_{j_m}$'' where $\langle S\rangle$, $\langle R\rangle$, $\langle O\rangle$ are special tokens. The overall input with $F_i$ facts is obtained as follows: ``cluster: $f_1$ $f_2$ $\ldots$ $f_{|F_i|}$''. The overall output with $G_i$ logical groups is obtained as follows: ``$g_1\langle BR \rangle  g_2 \langle BR \rangle\ldots \langle BR \rangle g_{|G_i|}$'' where each group $g$ is a concatenation of constituent facts. Overall, the model is trained using the standard categorical cross-entropy loss $L_{FO}$. 

The grouping of facts and the order in which these groups appear in the text is used as input for the long text generation.

\subsection{Long Text Generator Training}
The long text generator is a multilingual Transformer-based encoder-decoder model with the following training recipe. It uses coverage prompts to address the partially aligned nature of the training data. Further, it uses RL based training with reward functions to encourage grounded generations. 

\subsubsection{Coverage prompts to Reduce Hallucination}
\label{Coverage}
Ideally, in every instance of the dataset $D$, each target sentence $t_k$ should contain the same semantic information as in its aligned set of facts $A(t_k)$. But practically, the set of aligned facts $A(t_k)$ may not cover the entire semantics of the target sentence $t_k$. We refer to this problem as partially aligned nature of the labeled data. If we train on such partially aligned data, the long text generator is encouraged to generate extraneous information beyond the semantics present in the input facts, leading to hallucination.


To address this problem, we first train a coverage classifier that estimates the degree to which the set of aligned facts $A(t_k)$ cover the semantics of the target sentence $t_k$. To train this classifier, we obtain coverage annotations for a part $D_{cov}$ of the dataset $D$. Each target sentence $t_k$ for every instance in $D_{cov}$ is labeled with one of the two classes: complete coverage or partial coverage. The coverage classifier is a multilingual Transformer-based encoder with a classifier head which takes $t_k$ and a string representation of $A(t_k)$ separated by a [SEP] token. Based on a threshold applied on confidence score with which the classifier predicts a fact-reference pair as completely aligned,  we determine a coverage class (one of low, medium or high) for each of our training samples such that there are equal number of training instances for each of the classes per language.

While training the long text generator, we also incorporate the predicted coverage class as part of the input. Each training instance for long text generator model consists of a sentence $t_k$ across all samples from $D$. At train time, we use the ground truth set of English facts aligned with $t_k$ as input rather than using logical groups obtained from fact organizer.  Overall, the input format for the long text generator is  ``generate $l_i$ $c_{ik}$:'' followed by a linearized string of facts in $A(t_k)$, where $l_i$ is the target language of the sentence $t_k$ and $c_{ik}$ is the coverage class predicted using the coverage classifier. The long text generator is trained using the standard categorical cross-entropy loss $L_{TG}$. At inference time, we expect to generate sentences with high coverage and hence, we pass $c$ always as ``High'' at inference time.


\subsubsection{Reinforcement Learning for Improved Generation Quality}

Further, we obtain better quality output with deep reinforcement learning using task-specific reward functions which motivate the model to generate outputs which are (a) syntactically aligned to ground truth output and (b) semantically aligned to input English facts.

\noindent\textbf{Source Entailment Reward ($R_{SE}$)}: Given an instance with input as $A(t_k)$ and reference text $t_k$, source entailment reward measures the semantic similarity between the generated text and source English facts $A(t_k)$. The English fact tokens are not directly comparable with generated target language tokens. To bridge this gap, we introduce the notion of entailment probability, which is based on the probabilities that the presence of ngrams in the generated text is ``correct'' given the associated English facts. Estimating this probability is in itself a challenging language understanding task. Let $y_k$ be the generated sentence text. Let $y_k^n$ denote the list of all ngrams of $y_k$ of order $n$. Let $b$ denote one of such ngrams. Further, consider every token $w$ in an ngram $b$. First, we compute entailment probability of token $w$ being entailed by the source as the maximum of its probabilities of being entailed by each lexical item (subject, relation, object, or qualifier) $v$ of a fact in the source.
\begin{equation} 
P (w \impliedby A(t_k)) = \max_{v \in A(t_K)} P (w \impliedby v)
\label{eq:tokenEntailmentProb}
\end{equation}
\noindent where $P (w \impliedby v)$ is estimated by using similarity scores from MuRIL embeddings of the token $w$ and lexical item $v$.
Using this, we compute the entailment probability of ngram $b$ being entailed as the geometric average of entailment probabilities of each of the constituent tokens as follows.
\begin{equation} 
P (b \impliedby A(t_k)) = \left(\prod_{w \in b} P (w \impliedby A(t_k))\right)^{1/|b|}
\label{eq:ngramEntailmentProb}
\end{equation}
\noindent where $|b|$ is the order of the ngram $b$. Lastly, entailment score of generated sentence $y_k$ for ngrams of order $n$ with respect to the aligned ground truth facts is obtained by taking mean of entailment probabilities of each of the constituent ngrams as follows.
\begin{equation}
ES^n(y_k,A(t_k)) =  \frac{\sum_{b \in y_k^n} (P(n \impliedby A(t_k)))} {|y_k^n|}
\end{equation}
\noindent where $|y_k^n|$ denotes the number of ngrams in $y_k^n$. Lastly, entailment score $ES(y_k,A(t_k))$ of generated sentence $y_k$ with respect to the aligned ground truth facts is obtained by taking geometric mean of $ES^n(y_k,A(t_k))$ across all orders. The final source entailment reward is given by $R_{SE}=\lambda_{SE} \times ES (y_k, A(t_k))$ where $\lambda_{SE}$ is a tunable hyperparameter controlling the importance of this reward in the overall objective to be optimized.

\noindent\textbf{Target Similarity Reward ($R_{TS}$)}:  This measures the syntactic similarity between the generated text $y_k$ and reference text $t_k$. We measure this similarity using the BLEU metric. Thus, $R_{TS}=\lambda_{TS} \times BLEU (y_k, t_k)$ where $\lambda_{TS}$ is a tunable hyperparameter controlling the importance of this reward in the overall objective to be optimized.

The rewards are used for policy learning. 
We employ the policy gradient algorithm~\cite{williams1992simple} to maximize the expected reward (source entailment 
and/or target similarity) of the generated sequence $y_k$, whose gradient with respect to the parameters
$\phi$ of the neural network model is estimated by sampling as follows.
\begin{equation}
\Delta_{\phi} J(\phi)=E[R.\Delta_{\phi} \log(P(y_k|x;\phi))]
\end{equation}
\noindent where $R$ is the $R_{SE}$ reward and/or the $R_{TS}$ reward, $y_k$
is sampled from the distribution of model
outputs at each decoding time step, $x$ (which includes $A(t_k)$, language ID $l_i$ and the coverage prompt) is the input to the model, and $\phi$ are the parameters of the long text generation model. The overall objectives for $\phi$ are the loss of the
base model $L_{TG}$ and the policy gradient
of the different rewards.


\subsection{Grounded Decoding during Inference} 

To reduce hallucination, at inference time, we use a decoding strategy that reduces the generation of text that is unsupported by the source, similar to \cite{tian2019sticking}. This is based on the intuition that every word generated by the model should be entailed by the source facts, as long as the word captures some semantics from the source facts. Wrongly associating a content phrase (e.g. France) to the language model, simply because it seems more fluent
(e.g. Paris France is fluent), might be a major cause of hallucination; since the facts may be discussing about the city of Paris in Texas, USA. 

We encode this intuition in the decoding process as follows. At time $t$, while decoding the text $y_k$, we choose the top $k$ tokens $w$ based on their language modeling probabilities $P(w|y_{k[1:t-1]},x;\phi)$. For each of these tokens $w$, we compute entailment probabilities $P (w \impliedby A(t_k))$ using Eq.~\ref{eq:tokenEntailmentProb}. Then, we perform beam search using a combination of these two probabilities as follows: $P(w|y_{k[1:t-1]},x;\phi)\times P (w \impliedby A(t_k))^{\lambda_{EF}}$ instead of just using the original language modeling probabilities. 


\subsection{Overall XFLT Inference}
To summarize, the overall inference pipeline of our proposed system for XFLT works as follows.
Given a set of English facts $F_i$ for the $i$-th test instance, our fact organizer model outputs ordered fact clusters $G_i=g_1,g_2,\ldots,g_{|G_i|}$. Each fact  cluster $\{g_k\}_{k=1}^{|G_i|}$ is then processed individually by our long text generator module along with grounded decoding to generate the output sentence $y_k$. Finally, these sentences are concatenated to generate the prediction paragraph $Y_i=\textit{concat}(y_1, y_2, \ldots, y_k)$. Hyper-parameter details of various methods are provided along with the code.

\section{Experiments and Results}
\label{sec:experiments}

\subsection{Dataset}
We derive our dataset, \textsc{XLAlign}, from an existing dataset, XAlignV2~\cite{sagare2022xf2t} (which is a revised version of XAlign~\cite{abhishek2022xalign}). \textsc{XAlignV2} is a cross-lingual fact to short text dataset with $\sim$0.55M (English facts, target language sentence) example pairs across 12 languages, of which 7425 pairs have been manually annotated. Example pairs corresponding to the same entity from \textsc{XAlignV2} are combined to obtain example (English facts, target language paragraph) pairs for our dataset, \textsc{XLAlign}. The combination is done by a union of the English facts of corresponding  \textsc{XAlignV2} examples, and a concatenation of sentences as per their order in the original Wikipedia article to create multi-sentence descriptions. In total, the \textsc{XLAlign} dataset contains 125,106 paragraphs across 12 different languages. This is summarized in Table~\ref{tab:dataset} which shows average number of facts, sentences, words per instance and instance counts in the train, validation, test splits. Compared to existing cross-lingual fact to short text datasets which contain one sentence per example, \textsc{XLAlign} contains 2.9 sentences and 47.7 words on average. 

\begin{table}
\centering
\scriptsize
\begin{tabular}{|l|ccc|c|c|c|}
\hline
\multicolumn{1}{|c|}{\multirow{2}{*}{Language}} & \multicolumn{3}{c|}{Instance Counts} & \multicolumn{1}{c|}{Avg} & \multicolumn{1}{c|}{\multirow{1}{*}{Avg}} & \multicolumn{1}{c|}{\multirow{1}{*}{Avg}} \\ \cline{2-4}
\multicolumn{1}{|c|}{} & \multicolumn{1}{c|}{Train} & \multicolumn{1}{c|}{Val} & Test & \multicolumn{1}{c|}{ \#Facts} & \multicolumn{1}{c|}{\#Sents} & \multicolumn{1}{c|}{\#Words} \\ \hline
Assamese (as) & \multicolumn{1}{c|}{799} & \multicolumn{1}{c|}{159} & 111 & 7.0 & 4.3 & 66.9 \\ \hline
Bengali (bn) & \multicolumn{1}{c|}{14,858} & \multicolumn{1}{c|}{2,968} & 1,984 & 7.5 & 3.8 & 59.0 \\ \hline
English (en) & \multicolumn{1}{c|}{32,176} & \multicolumn{1}{c|}{6,427} & 4,292 & 5.3 & 2.4 & 41.2 \\ \hline
Gujarati (gu) & \multicolumn{1}{c|}{901} & \multicolumn{1}{c|}{179} & 121 & 6.0 & 3.3 & 55.6 \\ \hline
Hindi (hi) & \multicolumn{1}{c|}{9,266} & \multicolumn{1}{c|}{1,850} & 1,239 & 5.2 & 2.6 & 51.9 \\ \hline
Kannada (kn) & \multicolumn{1}{c|}{2,026} & \multicolumn{1}{c|}{404} & 273 & 6.6 & 3.7 & 51.1 \\ \hline
Malayalam (ml) & \multicolumn{1}{c|}{8,363} & \multicolumn{1}{c|}{1,671} & 1,117 & 6.0 & 3.2 & 40.4 \\ \hline
Marathi (mr) & \multicolumn{1}{c|}{5,394} & \multicolumn{1}{c|}{1,077} & 722 & 4.5 & 2.0 & 31.6 \\ \hline
Odia (or) & \multicolumn{1}{c|}{1,742} & \multicolumn{1}{c|}{348} & 237 & 6.9 & 4.1 & 63.0 \\ \hline
Punjabi (pa) & \multicolumn{1}{c|}{5,454} & \multicolumn{1}{c|}{1,085} & 731 & 6.5 & 3.1 & 84.1 \\ \hline
Tamil (ta) & \multicolumn{1}{c|}{10,026} & \multicolumn{1}{c|}{2,004} & 1,340 & 4.8 & 2.8 & 37.1 \\ \hline
Telugu (te) & \multicolumn{1}{c|}{2,820} & \multicolumn{1}{c|}{563} & 379 & 6.2 & 3.7 & 46.3 \\ \hline
\hline
All & \multicolumn{1}{c|}{93,825} & \multicolumn{1}{c|}{18,735} & 12,546 & 5.8 & 2.9 & 47.7 \\ \hline
\end{tabular}
\caption{Dataset statistics for the \textsc{XLAlign} dataset.}
\label{tab:dataset}
\end{table}

\begin{figure}[!t]
    \centering
    \includegraphics[width=\columnwidth]{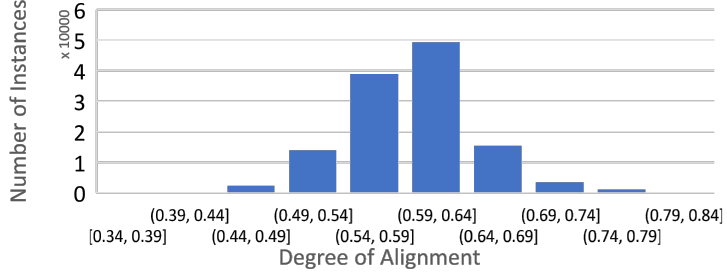}
    \caption{Distribution of degree of alignment across dataset instances in \textsc{XLAlign}}
    \label{fig:coverage}
\end{figure}

    \textsc{XAlignV2} contains examples with varying level of alignment between English facts and labeled target language sentences. This means that some semantics in the sentence is not captured by the corresponding facts. In order to quantify this partial alignment, we use scores from the coverage classifier described in Section \ref{Coverage} and illustrated in Fig.~\ref{fig:coverage}. This classifier was trained on binary labels obtained for 4376 examples. The classifier leads to a micro-averaged F1 of 0.9.

We split the dataset into train:validation:test in the ratio 75:15:10 as follows. To create a high-quality test and validation sets, the examples in \textsc{XLAlign} were partitioned such that in the test and validation set, the ground truth target language paragraph 
contains least amount of extra information which is not covered by corresponding English facts. The train, validation and test split for each of the languages was also stratified based on the number of sentences per entity in the ground truth so that each of the splits contains equal proportion of paragraphs of different lengths.


After looking at the distribution of number of facts and sentences respectively across various languages in the \textsc{XLAlign} dataset, we Note that the dataset contains sizeable number of instances across various languages. Also, while creating the dataset we ensured that the number of sentences per example is limited to a maximum of 10 which leads to $\sim$1.6\% examples with 20+ facts. 






\begin{table*}[!t]
    \centering
    \scriptsize
    \begin{tabular}{|l|c|c|c|c|c|c|}
    \hline
&\multicolumn{3}{c|}{All Test Instances}&\multicolumn{3}{c|}{Test Instances with $\geq$2 sentences}\\
\hline
&BLEU&chrF++&XPARENT&BLEU&chrF++&XPARENT\\
\hline
Single-Sentence XFST~\cite{abhishek2022xalign,moussallem2020nabu}&15.515&45.410&42.202&14.059&44.171&40.301\\
\hline
Multi-Sentence XFST&18.660&37.621&50.338&15.873&37.067&50.327\\
\hline
Fact Organizer+Single-Sentence XFST&20.395&44.136&52.679&18.227&43.366&52.628\\
\hline
Fact Organizer+CP&22.060&48.821&55.271&18.442&48.119&55.074\\
\hline
Fact Organizer+CP+RL&22.663&49.532&55.328&18.760&48.717&54.966\\
\hline
Fact Organizer+CP+RL+GD&\textbf{23.010}&\textbf{50.142}&\textbf{56.555}&\textbf{19.036}&\textbf{49.318}&\textbf{56.132}\\
\hline
    \end{tabular}
    \caption{Performance Comparison of various methods for XFLT task.}
    \label{tab:mainResults}
\end{table*}

\subsection{Metrics}
We use two standard natural language generation metrics: BLEU~\cite{papineni2002bleu}\footnote{Specifically, we use the implementation provided at \url{https://github.com/mjpost/sacrebleu}} and chrF++~\cite{popovic2017chrf++}. But these metrics rely on the reference text. This is problematic because in XFLT, the reference and the source do not align entirely, i.e., the reference text may have extra information not specifically mentioned in the input text. Hence, a source-dependent metric is suitable for XFLT. Further, since the task involves cross-lingual modeling, we propose XPARENT, which is a modified version of PARENT adapted for cross-lingual settings.



Given generated text $y$, target reference text $t$ and corresponding source facts $A(t)$, we define XPARENT($y,t,A(t)$) as the F1 score (or harmonic mean) of entailed precision (EP) and entailed recall (ER) which in turn are defined as follows.

Entailed precision (EP) is computed as geometric average of entailed precision $EP^n$ for ngrams of order $n$=1 to $n$=4. $EP^n$ is further calculated as follows. Let $y^n$ and $t^n$ denote the list of all ngrams of order $n$ of $y$ and $t$ respectively. Let $b$ denote one of such ngrams in $y^n$. We consider the ngram $b$ to be correct either if it occurs in the reference $t$, or if it has a high probability of being entailed by the source facts $A(t)$. 
Let $P(b\in t^n)=\min(\#(b,y^n), \#(b,t^n))/\#(b,y^n)$ 
where $\#(b,\circ)$ indicates number of times $b$ occurs in $\circ$.
Entailed precision $EP^n$ for ngrams of order $n$ is given by:
\begin{equation}
    EP^n=\frac{\sum_{b\in y^n}\left[\left[P(b\in t^n)+P(b\notin t^n)P(b\impliedby A(t))\right]\times \#(b,y^n)\right]}{\sum_{b\in y^n}\#(b,y^n)}
\end{equation}
 In words, an ngram receives a reward of 1 if it appears in the reference, with probability $P(b\in t^n)$, and otherwise it receives a reward of $P(b\impliedby A(t))$ which is computed using Eq.~\ref{eq:ngramEntailmentProb}. Both numerator and denominator are weighted by the count of the ngram in $y^n$. $P(b\in t^n)$ rewards an ngram for appearing as many times as it appears in the reference, not more. 

Entailed recall (ER) is computed against both the reference ($ER(t
)$), to ensure proper sentence structure in the generated text, and the input facts ($ER(A(t))$), to ensure that texts which mention more information from the facts get higher scores. These are combined using a geometric average as follows.
\begin{equation}
    ER=ER(t)^{\lambda_R}ER(A(t))^{1-\lambda_R}
\end{equation}
The parameter $\lambda_R$ trades-off how much the generated text should match the reference, versus how much it should cover information from the facts.

Entailed recall $ER(t)$ with respect to reference $t$ is computed as geometric average of $ER^n(t)$ for ngrams of order $n$=1 to $n$=4. We compute $ER^n(t)$ as follows. 
\begin{equation}
ER(t)=\frac{\sum_{b\in t^n}\left[\min(\#(b,y^n), \#(b,t^n))P(b\impliedby A(t))\right]}{\sum_{b\in t^n}\left[\#(b,t^n)P(b\impliedby A(t))\right]}
\end{equation}
Entailed recall $ER(A(t))$ with respect to source facts $A(t)$ is computed at a word level as follows.
\begin{equation}
ER(A(t))=\frac{\sum_{w\in A(t)}\left[I[P(w\impliedby y)>\tau]\times \#(w,A(t))\right]}{\sum_{w\in A(t)} \#(w,A(t))}
\end{equation}
\noindent where $\tau$ is a threshold tuned by manual inspection, $w$ is a unique word in the concatenated string representation of facts in $A(t)$, $I[c]$ is the indicator function which takes a value of 1 if the condition $c$ is true, else 0, and $P(w\impliedby y)$ is computed using Eq.~\ref{eq:tokenEntailmentProb}.

\subsection{Fact Organizer Quality Evaluation}

\begin{figure}
\begin{minipage}{0.48\columnwidth}
\centering
    \includegraphics[width=\textwidth]{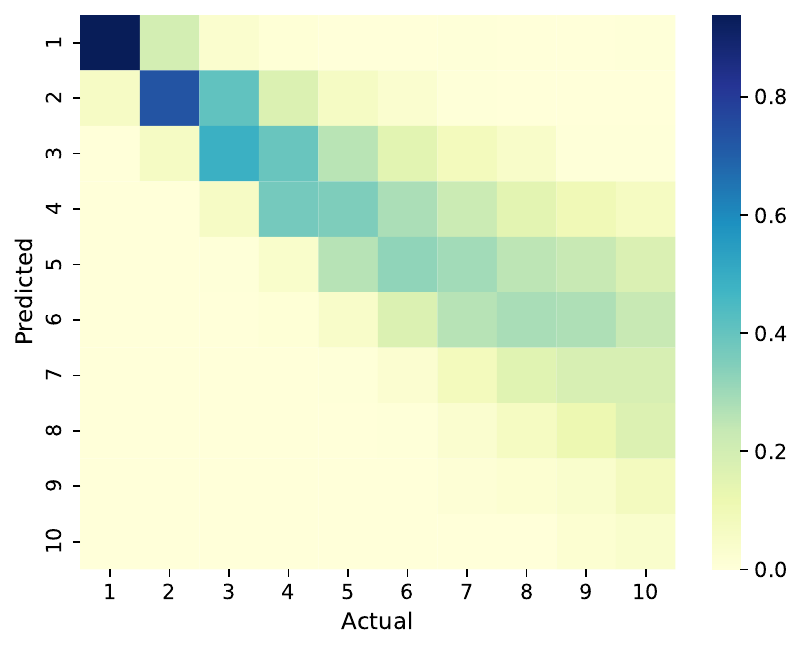}
\end{minipage}
\hfill
\begin{minipage}{0.48\columnwidth}
\centering
    \includegraphics[width=\textwidth]{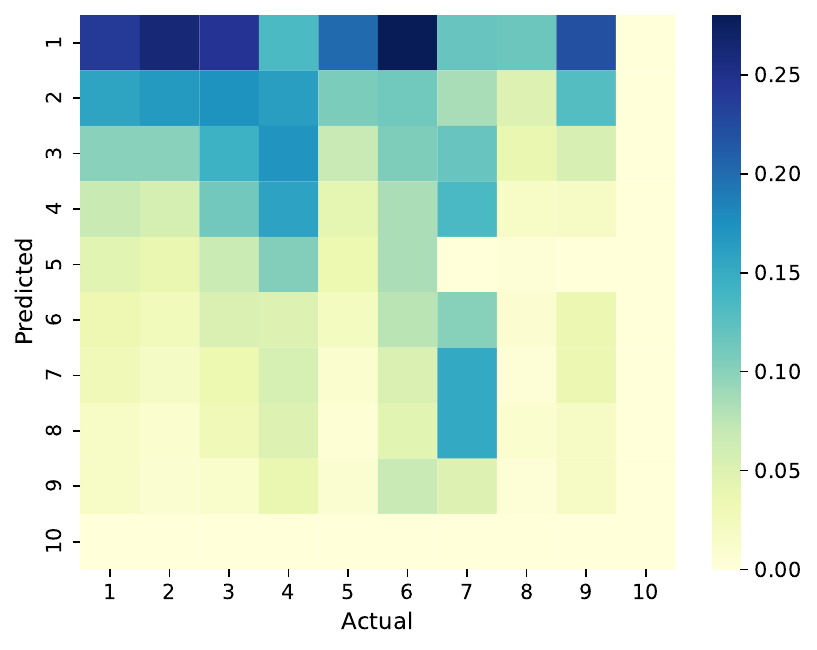}
\end{minipage}
    \caption{Heatmap comparing actual versus predicted number of logical groups using the proposed fact organizer(left) and MuRIL-base classifier(right).}
    \label{fig:numClustersPrediction}
\end{figure}

For our fact organizer, we use mT5-small. It provides a micro-F1 score of 0.595 and an MSE of 1.28 on average for prediction of the number of logical groups. For comparison, we also trained a MuRIL-base multi-class classifier to predict number of logical groups on XLAlign train set using categorical cross-entropy loss. This method provides much lower micro-F1 score of 0.245 and an MSE of 4.67 . Further, Fig.~\ref{fig:numClustersPrediction} shows the heatmap comparing actual versus predicted number of logical groups using the proposed fact organizer (left) and MuRIL-base classifier (right). From the heatmap as well as the micro-F1 and MSE values it is clear that a MuRIL-base classifier is poor at predicting the number of clusters.

\begin{table*}
\centering
\scriptsize
\begin{tabular}{|l|ccc|ccc|ccc|ccc|ccc|}
\hline
 &
  \multicolumn{3}{c|}{Punjabi} &
  \multicolumn{3}{c|}{English} &
  \multicolumn{3}{c|}{Hindi} &
  \multicolumn{3}{c|}{Marathi}& \multicolumn{3}{c|}{Telugu} \\ \hline
 &
  \multicolumn{1}{l|}{F} &
  \multicolumn{1}{l|}{R} &
  C &
  \multicolumn{1}{l|}{F} &
  \multicolumn{1}{l|}{R} &
  C &
  \multicolumn{1}{l|}{F} &
  \multicolumn{1}{l|}{R} &
  C &
  \multicolumn{1}{l|}{F} &
  \multicolumn{1}{l|}{R} &
  C &
  \multicolumn{1}{l|}{F} &
  \multicolumn{1}{l|}{R} &
  C \\ \hline
Ours &
  \multicolumn{1}{l|}{53} &
  \multicolumn{1}{l|}{65} &
  64 &
  \multicolumn{1}{l|}{42} &
  \multicolumn{1}{l|}{33} &
  31 &
  \multicolumn{1}{l|}{46} &
  \multicolumn{1}{l|}{45} &
  52 &
  \multicolumn{1}{l|}{42} &
  \multicolumn{1}{l|}{55} &
  59 
  &
  \multicolumn{1}{l|}{21} &
  \multicolumn{1}{l|}{54} &
  68\\ \hline
Multi-Sentence XFST &
  \multicolumn{1}{l|}{31} &
  \multicolumn{1}{l|}{19} &
  15 &
  \multicolumn{1}{l|}{26} &
  \multicolumn{1}{l|}{15} &
  19 &
  \multicolumn{1}{l|}{35} &
  \multicolumn{1}{l|}{35} &
  35 &
  \multicolumn{1}{l|}{29} &
  \multicolumn{1}{l|}{30} &
  31
  &
  \multicolumn{1}{l|}{53} &
  \multicolumn{1}{l|}{19} &
  8\\ \hline
Both equal &
  \multicolumn{1}{l|}{16} &
  \multicolumn{1}{l|}{16} &
  22 &
  \multicolumn{1}{l|}{32} &
  \multicolumn{1}{l|}{52} &
  50 &
  \multicolumn{1}{l|}{19} &
  \multicolumn{1}{l|}{21} &
  13 &
  \multicolumn{1}{l|}{29} &
  \multicolumn{1}{l|}{15} &
  10&
  \multicolumn{1}{l|}{26} &
  \multicolumn{1}{l|}{27} &
  24 \\ \hline
\end{tabular}
\vspace{-5pt}
    \caption{Human Evaluation: Percent times each method was preferred when compared to Multi-Sentence XFST baseline. F=Fidelity, R=recall, C=coherence.}
\label{tab:humanEvalResults}
\end{table*}

\begin{table*}
\scriptsize
\centering
\begin{tabular}{|c|llllll|llllll|}
\hline

\multicolumn{1}{|c|}{\multirow{3}{*}{Lang}} & \multicolumn{6}{c|}{Single-Sentence XFST}                                                                                                                                           & \multicolumn{6}{c|}{Fact   Organizer+CP+RL+GD}                                                                                                                                      \\ \cline{2-13} 
\multicolumn{1}{|c|}{}                  & \multicolumn{3}{c|}{All Test Instances}                                                  & \multicolumn{3}{c|}{Test Instances with $\geq$2 sentences}                      & \multicolumn{3}{c|}{All Test Instances}                                                  & \multicolumn{3}{c|}{Test Instances with $\geq$2 sentences}                      \\ \cline{2-13} 
\multicolumn{1}{|c|}{}                  & \multicolumn{1}{l|}{BLEU}   & \multicolumn{1}{l|}{chrF++} & \multicolumn{1}{l|}{XPARENT} & \multicolumn{1}{l|}{BLEU}   & \multicolumn{1}{l|}{chrF++} & \multicolumn{1}{l|}{XPARENT} & \multicolumn{1}{l|}{BLEU}   & \multicolumn{1}{l|}{chrF++} & \multicolumn{1}{l|}{XPARENT} & \multicolumn{1}{l|}{BLEU}   & \multicolumn{1}{l|}{chrF++} & \multicolumn{1}{l|}{XPARENT} \\ \hline
as                                      & \multicolumn{1}{c|}{5.092}  & \multicolumn{1}{c|}{34.406} & \multicolumn{1}{c|}{26.786}  & \multicolumn{1}{c|}{5.035}  & \multicolumn{1}{c|}{34.062} & 26.613                       & \multicolumn{1}{c|}{8.119}  & \multicolumn{1}{c|}{43.359} & \multicolumn{1}{c|}{40.311}  & \multicolumn{1}{c|}{7.232}  & \multicolumn{1}{c|}{43.538} & 41.362                       \\ \hline
bn                                      & \multicolumn{1}{c|}{16.456} & \multicolumn{1}{c|}{51.106} & \multicolumn{1}{c|}{43.501}  & \multicolumn{1}{c|}{16.230} & \multicolumn{1}{c|}{50.815} & 42.506                       & \multicolumn{1}{c|}{25.216} & \multicolumn{1}{c|}{58.769} & \multicolumn{1}{c|}{62.993}  & \multicolumn{1}{c|}{22.645} & \multicolumn{1}{c|}{58.710} & 62.495                       \\ \hline
en                                      & \multicolumn{1}{c|}{22.211} & \multicolumn{1}{c|}{50.862} & \multicolumn{1}{c|}{56.545}  & \multicolumn{1}{c|}{19.578} & \multicolumn{1}{c|}{49.263} & 54.245                       & \multicolumn{1}{c|}{30.647} & \multicolumn{1}{c|}{53.916} & \multicolumn{1}{c|}{68.670}  & \multicolumn{1}{c|}{25.703} & \multicolumn{1}{c|}{52.771} & 67.574                       \\ \hline
gu                                      & \multicolumn{1}{c|}{6.621}  & \multicolumn{1}{c|}{32.977} & \multicolumn{1}{c|}{29.204}  & \multicolumn{1}{c|}{6.109}  & \multicolumn{1}{c|}{32.454} & 28.235                       & \multicolumn{1}{c|}{13.598} & \multicolumn{1}{c|}{40.644} & \multicolumn{1}{c|}{43.824}  & \multicolumn{1}{c|}{10.578} & \multicolumn{1}{c|}{39.945} & 45.501                       \\ \hline
hi                                      & \multicolumn{1}{c|}{14.544} & \multicolumn{1}{c|}{44.457} & \multicolumn{1}{c|}{43.320}  & \multicolumn{1}{c|}{16.504} & \multicolumn{1}{c|}{44.631} & 41.274                       & \multicolumn{1}{c|}{25.951} & \multicolumn{1}{c|}{48.260} & \multicolumn{1}{c|}{58.999}  & \multicolumn{1}{c|}{20.972} & \multicolumn{1}{c|}{47.214} & 58.461                       \\ \hline
kn                                      & \multicolumn{1}{c|}{4.280}  & \multicolumn{1}{c|}{31.220} & \multicolumn{1}{c|}{21.893}  & \multicolumn{1}{c|}{4.200}  & \multicolumn{1}{c|}{30.769} & 21.428                       & \multicolumn{1}{c|}{7.551}  & \multicolumn{1}{c|}{36.216} & \multicolumn{1}{c|}{39.051}  & \multicolumn{1}{c|}{6.426}  & \multicolumn{1}{c|}{36.141} & 40.650                       \\ \hline
ml                                      & \multicolumn{1}{c|}{6.550}  & \multicolumn{1}{c|}{37.892} & \multicolumn{1}{c|}{24.741}  & \multicolumn{1}{c|}{6.724}  & \multicolumn{1}{c|}{37.479} & 24.342                       & \multicolumn{1}{c|}{10.507} & \multicolumn{1}{c|}{41.386} & \multicolumn{1}{c|}{37.125}  & \multicolumn{1}{c|}{9.113}  & \multicolumn{1}{c|}{41.284} & 39.084                       \\ \hline
mr                                      & \multicolumn{1}{c|}{22.529} & \multicolumn{1}{c|}{41.051} & \multicolumn{1}{c|}{40.656}  & \multicolumn{1}{c|}{12.057} & \multicolumn{1}{c|}{33.124} & 32.993                       & \multicolumn{1}{c|}{29.859} & \multicolumn{1}{c|}{51.130} & \multicolumn{1}{c|}{56.449}  & \multicolumn{1}{c|}{18.502} & \multicolumn{1}{c|}{45.948} & 51.947                       \\ \hline
or                                      & \multicolumn{1}{c|}{17.632} & \multicolumn{1}{c|}{52.457} & \multicolumn{1}{c|}{42.941}  & \multicolumn{1}{c|}{18.114} & \multicolumn{1}{c|}{52.218} & 42.990                       & \multicolumn{1}{c|}{26.598} & \multicolumn{1}{c|}{60.014} & \multicolumn{1}{c|}{50.528}  & \multicolumn{1}{c|}{26.848} & \multicolumn{1}{c|}{60.352} & 52.334                       \\ \hline
pa                                      & \multicolumn{1}{c|}{10.939} & \multicolumn{1}{c|}{35.286} & \multicolumn{1}{c|}{37.206}  & \multicolumn{1}{c|}{10.062} & \multicolumn{1}{c|}{34.522} & 35.458                       & \multicolumn{1}{c|}{15.837} & \multicolumn{1}{c|}{39.778} & \multicolumn{1}{c|}{52.493}  & \multicolumn{1}{c|}{12.220} & \multicolumn{1}{c|}{39.276} & 50.600                       \\ \hline
ta                                      & \multicolumn{1}{c|}{6.637}  & \multicolumn{1}{c|}{42.681} & \multicolumn{1}{c|}{22.951}  & \multicolumn{1}{c|}{5.850}  & \multicolumn{1}{c|}{41.774} & 21.592                       & \multicolumn{1}{c|}{11.912} & \multicolumn{1}{c|}{44.941} & \multicolumn{1}{c|}{36.687}  & \multicolumn{1}{c|}{9.124}  & \multicolumn{1}{c|}{45.140} & 37.933                       \\ \hline
te                                      & \multicolumn{1}{c|}{3.863}  & \multicolumn{1}{c|}{29.620} & \multicolumn{1}{c|}{24.246}  & \multicolumn{1}{c|}{4.118}  & \multicolumn{1}{c|}{29.391} & 23.887                       & \multicolumn{1}{c|}{8.488}  & \multicolumn{1}{c|}{39.591} & \multicolumn{1}{c|}{38.409}  & \multicolumn{1}{c|}{7.112}  & \multicolumn{1}{c|}{39.465} & 40.101                       \\ \hline\hline
All                                     & \multicolumn{1}{c|}{15.515} & \multicolumn{1}{c|}{45.410} & \multicolumn{1}{c|}{42.202}  & \multicolumn{1}{c|}{14.059} & \multicolumn{1}{c|}{44.171} & 40.301                       & \multicolumn{1}{c|}{23.010} & \multicolumn{1}{c|}{50.142} & \multicolumn{1}{c|}{56.555}  & \multicolumn{1}{c|}{19.036} & \multicolumn{1}{c|}{49.318} & 56.132                       \\ \hline
\end{tabular}
\vspace{-5pt}

\caption{Language-wise Performance Comparison of the baseline XFST method and our proposed method.}
\label{tab:langWiseResults}
\end{table*}

Further, we wished to evaluate the quality of the discovered clusters using our fact organizer. We compute the quality as follows. First, given the discovered clusters and ground truth clusters, we compute 1:1 correspondence between them by modeling this as a linear sum assignment problem\footnote{\url{https://docs.scipy.org/doc/scipy/reference/generated/scipy.optimize.linear_sum_assignment.html}} and solve it using the Hungarian Method~\cite{kuhn1955hungarian}. If number of discovered clusters is different from the number of ground truth clusters, the extra clusters on either side remain unassigned. Post the assignment, one can measure accuracy based on number of data points accurately clustered compared to ground truth. For our fact organizer, the average accuracy across test instances with $\geq$2 sentences turns out to be 81.49\% which implies that our fact organizer is extremely effective at clustering facts into the expected logical groups.

Lastly, our fact organizer is also responsible for ordering the logical groups. To measure the quality of this ordering of logical groups, we can compare with the ground truth ordering of sentences. We perform this comparison using Kendall rank correlation coefficient ($\tau$)~\cite{kendall1938new} which is in the range [0,1] -- higher the better. We find that the average Kendall-$\tau$ across test instances with $\geq$2 sentences turns out to be 0.696. This implies that our fact organizer not just discovers the right clusters but also sequences them in the expected order effectively.

\subsection{Long Text Generator Quality Evaluation}

For the long text generation, we use pretrained mT5-small as the base model architecture. 

\noindent\textbf{Baselines}: Our work is closest to Cross-Lingual Fact to Short Text (XFST) methods. Hence, we compare our proposed method with two baseline approaches both of which also use the same base model architecture: Single-Sentence XFST and Multi-Sentence XFST. Multi-Sentence XFST is finetuned on XLAlign dataset where the input consists of a large number of English facts and the model is trained to generate multiple native language sentences. For training Single-sentence XFST model, we first split each instance in XLAlign train set such that each instance in the split dataset contains one  native language sentence paired with the correspondence set of English facts. Single-Sentence XFST is then finetuned on this split dataset.


\noindent\textbf{Ablations}: Our full proposed method (Fact Organizer+CP+RL+GD) consists of several components: mT5 for clustering, coverage prompts, RL for improved generation quality and grounded decoding. To evaluate the importance of each component, we evaluate multiple ablations as follows:
    (1) Fact Organizer+Single-Sentence XFST: Coverage prompts, RL for improved generation quality and grounded decoding are removed.
    (2) Fact Organizer+CP: RL for improved generation quality and grounded decoding are removed.
    (3) Fact Organizer+CP+RL: Grounded decoding is removed.

\noindent\textbf{Main Results}: Table~\ref{tab:mainResults} shows performance comparison between the baselines, our proposed method and its ablations, on the XLAlign test set. We show BLEU, chrF++ and XPARENT for two settings: all test instances, and test instances with $\geq$ 2 sentences. While ``all test instances'' contain $\sim$33\% instances with one sentence only (and is therefore similar to XFST setting), the ``test instances with $\geq$ 2 sentences'' is truly an XFLT setting. 

We make the following observations from Table~\ref{tab:mainResults}. (1) Results for the ``test instances with $\geq$ 2 sentences'' setting are typically lower compared to ``all test instances'' setting as expected. (2) Multi-sentence XFST is better than single-sentence XFST on BLEU and XPARENT. chrF++ is better for single-sentence XFST since its generations are relatively shorter and precise. (3) Fact Organizer helps improve the results for single-sentence XFST by a large margin. (4) Finetuning mT5 long text generator with coverage prompts leads to gains across all metrics. (5) RL based reward functions make the long text generator training more effective leading to gains across all metrics except XPARENT in the ``test instances with $\geq$ 2 sentences'' setting. We found that this minor decrease was because of a large decrease in entailed recall against the reference (ER(t)) for Tamil. We see consistent improvements across all metrics when using RL across all other languages. We also tried ablations using the two reward functions one by one, and found that both are needed for best results. (6) Finally, grounded decoding leads to the most accurate model. (7) All improvements for our full method (Fact Organizer+CP+RL+GD) are statistically significant compared to all baselines and ablations as measured using repeated measures ANOVA test with p-value < 0.05. 

\noindent\textbf{Language-wise Detailed Results for the Best Method}: We show detailed language-wise results for the baseline XFST method and our proposed method (Fact Organizer+CP+RL+GD) on the XLAlign test set in Table~\ref{tab:langWiseResults}. We observe that (1) Results with our proposed method (Fact Organizer+CP+RL+GD) are drastically better compared to the XFST method clearly showing that XFLT entails unique challenges different from XFST. (2) In the ``All Test Instances'' setting, BLEU improves relatively by 48.3\%. On the other hand, in the ``Test Instances with $\geq$2 sentences'' setting, XPARENT sees the maximum relative improvement of 39.3\%. (3) The biggest relative performance improvements are seen in Telugu, Gujarati and Kannada across metrics. Even in languages where XFST performed well, Fact Organizer+CP+RL+GD improves the metrics improves by $>\sim$1.5x.

\subsection{Qualitative Results}
\vspace{-2pt}
\noindent\textbf{Human evaluation results}: For five languages, we compare Multi-Sentence XFST baseline with our best method. Evaluations were performed by 8 annotators (2 each for en, hi, te; 1 each for pa,mr). Each evaluator annotated 100 random samples for their respective native language. Table~\ref{tab:humanEvalResults} shows the preference percentages based on fidelity, recall and coherence. Fidelity captures lack of hallucination. Recall captures how much of the semantics from facts were encoded in the output. Coherence assimilates how well the sentences are connected and how smooth is the flow of concepts in the generated output. We observe that in most cases, outputs from our proposed system are preferred over the best baseline. 

\noindent\textbf{Error Analysis}: We manually examine 50 examples with low scores using our best method, to analyse the source of possible errors. We found that the most common source was the model repeating a set of words multiple times in a loop. Other sources included missing out facts from the input in the representation and generating extraneous information. Diverging references also lead to lower BLEU and chrF++ scores. Finally, we observed that the model has learned fact association patterns strongly. For example, even if the input facts do not have death cause but just have date of death, the model hallucinates the death cause. Since the model does not have any knowledge about the position of the sentence in the paragraph, in some cases, it generates pronouns in the first sentence and referent nouns in later sentences. This could be solved by passing in relative positional information as part of the model input in the future.

\vspace{-7pt}
\section{Conclusions}
\label{sec:conclusion}

In this work we explored the XFLT problem for generation of multi-sentence paragraphs. We created a novel dataset, \textsc{XLAlign}, using the existing \textsc{XAlignV2} dataset, with a high quality test partition. We explore different methods such as explicit clustering of facts, coverage prompting, grounded decoding and reinforcement learning each of which  improve the quality of generation and address the problem of hallucination. These approaches can be used to directly generate Wikipedia like long text from structured data. We also define XPARENT score for evaluation of cross-lingual data-to-text problem which is of particular relevance for partially aligned ground truth text.


\bibliography{references}

\end{document}